\documentclass[11pt]{article}

\usepackage[T1]{fontenc}
\usepackage[utf8]{inputenc}
\usepackage{lmodern}
\usepackage[a4paper,margin=2.5cm]{geometry}
\usepackage{amsmath}
\usepackage{booktabs}
\usepackage{graphicx}
\usepackage{array}
\usepackage{xcolor}
\usepackage[numbers,square,sort&compress]{natbib}
\usepackage[hidelinks]{hyperref}
\usepackage{caption}
\usepackage{adjustbox}
\newcommand{\pp}{\,pp}

\begin{document}

\begin{center}
{\Large\bfseries How robust are MedGemma~2's medical gains?\\[0.3em]
\large An independent, contamination-aware audit against its own base model\par}
\vspace{1em}
Seda Bayat Toks\"oz$^{1,2}$ \qquad G\"ultekin I\c{s}\i k$^{1,2,*}$\\[0.6em]
\small $^{1}$Department of Computer Engineering, Faculty of Engineering, I\u{g}d\i r University, I\u{g}d\i r, T\"urkiye\\
\small $^{2}$High-Performance Computing \& Artificial Intelligence Laboratory (HIPERLAB), I\u{g}d\i r University,
I\u{g}d\i r, T\"urkiye\\
\small $^{*}$Corresponding author: \href{mailto:gultekin.isik@igdir.edu.tr}{gultekin.isik@igdir.edu.tr}\\
\small ORCID: Seda Bayat Toks\"oz 0000-0002-8427-9971; G\"ultekin I\c{s}\i k 0000-0003-3037-5586
\end{center}

\paragraph{Abstract}
\textbf{Background.} MedGemma~2 (released 3 December 2026) is a medically post-trained version of Gemma~4 with an
unchanged architecture. All published evidence for its medical gains comes from the developer, and its model card
names MedQA, MedMCQA and PubMedQA among its public data sources while warning that benchmark contamination may
inflate results.
\textbf{Methods.} We audited MedGemma~2 against its own base model, which shares its architecture, tokenizer, chat
template and generation configuration, with hypotheses specified in a dated plan before the main experiments. We evaluated the 4B models (E4B) on six English
multiple-choice benchmarks, three named in the card's training-data list and three not, with thinking on and off, using the
card's sampling settings and greedy decoding. Contamination was assessed with answer-preserving perturbations,
likelihood and option-completion probes, and a positive control in which we deliberately contaminated Gemma~4 E4B
with half of the MedQA test set. We also evaluated the 26B mixture-of-experts pair.
\textbf{Results.} The card's MedQA comparison replicated: 84.0\% versus 75.6\% with thinking on (difference
+8.3\pp, 95\% CI 6.0 to 10.7). The gain was not confined to datasets named in the card (difference-in-differences
$-$1.9\pp, $-$3.9 to 0.2) and was largest on MedXpertQA (+15.8\pp). When the correct option was replaced by ``None of
the other answers'', MedGemma~2's advantage grew to +19.7\pp. Probes showed no item-level memorization of MedQA. The
positive control showed that likelihood and completion probes detect exposure to question text but miss memorized
answers, which the ``None of the other answers'' perturbation detects. The gain depended strongly on the protocol:
greedy decoding collapsed MedGemma~2's thinking mode (14.0\% versus 83.5\% on 200 items), and with a 4,096-token
budget its MedXpertQA advantage reversed. At 26B, MedGemma~2 did not outperform Gemma~4 on MedQA, MMLU medical or MedXpertQA.
\textbf{Conclusions.} MedGemma~2's 4B gains survive the contamination checks we could run but depend on decoding
and token budget. Medical post-trained models should be compared with their own base models under fully reported
protocols, with probes and answer-level perturbations used together.

\paragraph{Keywords} Large language models $\cdot$ Medical question answering $\cdot$ Benchmark contamination $\cdot$
Model evaluation $\cdot$ MedGemma $\cdot$ Reproducibility

\clearpage
\section{Introduction}

Progress in medical large language models (LLMs) is usually reported as accuracy on public multiple-choice
benchmarks, above all MedQA, which is built from United States Medical Licensing Examination (USMLE)-style
questions~\citep{jin2021medqa,singhal2023medpalm,saab2024medgemini}. These numbers usually come from the developers
of the models. Two problems make them hard to interpret. First, public benchmark items can leak into training data,
and models can then score well by recalling items rather than by reasoning~\citep{magar2022contamination,
sainz2023trouble,zhou2023cheater,xu2024survey}. Second, accuracy depends on evaluation choices that are often left
unreported, such as the prompt, the option order and the decoding settings~\citep{sclar2024spurious,
zheng2024selectors,pezeshkpour2024order,alzahrani2024benchmarks}. Reasoning models add further choices: whether the
thinking mode is on, and how many tokens the model may generate. Open models are also routinely adapted to medicine
with parameter-efficient fine-tuning~\citep{toksoz2026qlora,toksoz2026medilora}, usually to maximize aggregate
accuracy even though errors differ in their clinical consequences~\citep{toksoz2026medilora}.

MedGemma~2 was released on 3 December 2026 in two sizes: a 4B multimodal model (E4B) and a 26B mixture-of-experts
model with about 4B active parameters (26B-A4B)~\citep{medgemma2card}. Its model card states that MedGemma~2 uses the
Gemma~4 architecture~\citep{gemma4report} without modification and is post-trained from Gemma~4 on medical data. For
text question answering the card reports MedGemma~2 E4B at 82.3\% on MedQA against 74.0\% for Gemma~4 E4B, a gain of
8.3 percentage points (pp). The gains it reports on other text benchmarks are smaller: +5.6\pp{} on PubMedQA,
+1.2\pp{} on MedMCQA and +2.6\pp{} on MMLU Med. The card lists MedQA, MedMCQA and PubMedQA among the public datasets
in its training-data section. It does not say which splits were used; because these datasets are also standard
evaluation benchmarks, it is unclear whether their test items were excluded from training. The card itself warns that pre-training contamination could overestimate generalization
and recommends validation on non-public data~\citep{medgemma2card}. It states that benchmark evaluations used Gemma~4's
default sampling parameters (temperature 1.0, top-$p$ 0.95, top-$k$ 64), but not whether thinking was enabled or
which token limit was used. The card reports no text question-answering results for the 26B model.

The release offers an unusually clean natural experiment. MedGemma~2 and Gemma~4 share the architecture, tokenizer,
chat template and generation configuration, so the difference between them isolates the effect of medical
post-training. Any contamination inherited from Gemma~4's pre-training affects both models and largely cancels in
their difference. What remains to explain is the effect of post-training itself: did it teach transferable
medical reasoning, or did it partly teach the benchmark?

We therefore ran an independent audit of MedGemma~2 against its own base model, with hypotheses specified before
the main experiments. Like rejection-capable audits of clinical data exports before secondary
use~\citep{toksoz2027ehraudit}, it asks whether a claimed result survives checks designed to break it, not only how
large it is. We asked six questions. (1)~Does the card's MedQA comparison replicate? (2)~Is the gain larger
on datasets named in the card's training-data list than on datasets not named there? (3)~Does the gain survive perturbations
that keep the question's content but break memorized answer patterns? (4)~Do contamination probes show item-level
memorization? And can these probes detect contamination at all, when we know it is present? (5)~How much does the
gain depend on the evaluation protocol? (6)~Does it hold at 26B?

Our contributions are: (i) an independent replication of the developer's text benchmark comparison under its
stated settings, with per-item paired statistics; (ii) a base-model-controlled test of contamination that combines
dataset-level, item-level and perturbation evidence; (iii) a positive control showing that two families of
contamination checks detect different kinds of contamination; and (iv) a quantification of how decoding and token
budget change the conclusion.

\section{Methods}

\subsection{Study design and pre-specified hypotheses}

The study compares each MedGemma~2 model with the Gemma~4 model it was post-trained from, on the same items, with the
same prompt, decoding settings and random seeds. The experimental plan, five hypotheses (H1--H5, Table~\ref{tab:hyp})
and the paper outline were recorded in a dated, version-controlled analysis plan on 4 December 2026, after a 200-item
pilot (Gemma~4 E4B and MedGemma~2 E4B on MedQA with greedy decoding) and before any of the experiments
reported here. Later changes to the plan are recorded in its version history and listed in
Section~\ref{sec:deviations}. The study used only public datasets and involved no human participants or patient data.

\subsection{Models}

Table~\ref{tab:models} lists the models and the exact Hugging Face revisions used. The primary comparison is
MedGemma~2 E4B versus Gemma~4 E4B. We also report MedGemma~1.5 4B~\citep{medgemma15card}, the previous release, as a
reference point only: it is built on Gemma~3~\citep{gemma3report} and therefore not part of the controlled comparison,
and it has no thinking mode. The 26B-A4B pair was evaluated for the scale question. All models were run in bfloat16
with only their language components loaded.

\begin{table}[t]
\centering\footnotesize
\caption{Models and the exact Hugging Face revisions used (fixed on 4 December 2026).}
\label{tab:models}
\begin{adjustbox}{max width=\textwidth}
\begin{tabular}{@{}llll@{}}
\toprule
Model & Revision & Base & Role \\
\midrule
\texttt{google/medgemma-2-E4B-it} & \texttt{394ee9f08c07} & Gemma~4 E4B & Primary model \\
\texttt{google/gemma-4-E4B-it} & \texttt{4ecc2ba63bca} & -- & Base model (control) \\
\texttt{google/medgemma-1.5-4b-it} & \texttt{91850547d9f0} & Gemma~3 4B & Earlier release; reference only \\
\texttt{google/medgemma-2-26B-A4B-it} & \texttt{7b3cfd24a901} & Gemma~4 26B-A4B & Scale analysis \\
\texttt{google/gemma-4-26B-A4B-it} & \texttt{4d7ae4984b7d} & -- & Scale analysis (control) \\
\bottomrule
\end{tabular}
\end{adjustbox}
\end{table}

\subsection{Benchmarks}

We used six English multiple-choice benchmarks (Table~\ref{tab:data}). Three are named in the MedGemma~2 card's
training-data list (``listed''): MedQA~\citep{jin2021medqa}, MedMCQA~\citep{pal2022medmcqa} and PubMedQA~\citep{jin2019pubmedqa}. Three
are not: the six medical subjects of MMLU~\citep{hendrycks2021mmlu} (anatomy, clinical knowledge, college biology,
college medicine, medical genetics and professional medicine), the health category of MMLU-Pro~\citep{wang2024mmlupro},
and the text subset of MedXpertQA~\citep{zuo2025medxpertqa}. MMLU appears in the card only as an evaluation result;
MMLU-Pro and MedXpertQA do not appear in the card at all. ``Not listed'' does not mean ``unseen'': these datasets may
have been in Gemma~4's pre-training data, but such exposure is shared by both models. MedXpertQA has been public since
January 2025, about two years before MedGemma~2's release. For MedMCQA we drew a random sample of 1,000 items (seed
2026) from the 4,183-item validation set. For PubMedQA we used the official 500-item test split of the expert-labelled
subset, with the abstract as context and the options \emph{yes}, \emph{no} and \emph{maybe}. We also used the MedQA
training split, only as material for the contamination probes. Every dataset was loaded from a fixed Hugging Face
revision (Appendix~\ref{app:data}).

\begin{table}[t]
\centering\small
\caption{Benchmarks. ``Listed'' means the dataset is named in the training-data list of the MedGemma~2 model card;
the card does not state which splits were used. MMLU appears in the card only as an evaluation result.}
\label{tab:data}
\begin{adjustbox}{max width=\textwidth}
\begin{tabular}{@{}llrcl@{}}
\toprule
Benchmark & Split used & Items & Options & Listed \\
\midrule
MedQA (USMLE, 4 options)~\citep{jin2021medqa} & test & 1,273 & 4 & yes \\
MedMCQA~\citep{pal2022medmcqa} & validation, random sample & 1,000 & 4 & yes \\
PubMedQA (PQA-L)~\citep{jin2019pubmedqa} & official test & 500 & 3 & yes \\
MMLU, six medical subjects~\citep{hendrycks2021mmlu} & test & 1,089 & 4 & no \\
MMLU-Pro, health~\citep{wang2024mmlupro} & test & 818 & 3--10 & no \\
MedXpertQA Text~\citep{zuo2025medxpertqa} & test & 2,450 & 10 & no \\
MedQA (USMLE, 4 options) & train (probes only) & 1,273 of 10,178 & 4 & yes \\
\bottomrule
\end{tabular}
\end{adjustbox}
\end{table}

\subsection{Prompt and answer extraction}

All models received the same single-turn English prompt asking for a final line of the form ``Answer: X''
(Appendix~\ref{app:prompts}); PubMedQA used the same prompt with the abstract added as context. No system prompt was
used except the thinking token that the chat template inserts when thinking is enabled. Answers were extracted from
the final response with the model's own reasoning removed, using a fixed sequence of rules (Appendix~\ref{app:extractor}).
A response with no extractable answer, including a response cut off by the token limit, was scored as wrong. All
arms were scored after the fact from the stored raw outputs, with the same extractor version (v3).

\subsection{Decoding protocols and inference engines}

\paragraph{Card protocol (primary).} We used the sampling settings that the card states were used for its benchmark
evaluations: temperature 1.0, top-$p$ 0.95 and top-$k$ 64~\citep{medgemma2card}. Thinking was evaluated both on and
off, through the chat template's switch. The token limit was 16,384 new tokens with thinking on and 4,096 with
thinking off, the upper ends of the card's ``typical'' ranges (8,192--16,384 and 1,024--4,096). Each item received a
fixed sampling seed, and both models received the same seed for the same item. MedQA was run with three seeds; the
other benchmarks with one.

\paragraph{Greedy protocol (secondary).} Greedy decoding is the default in many evaluation tools. We ran it on the
200 pilot items with both thinking modes (limits 8,192 and 1,024 tokens, the pilot's limits), and on the full MedQA
test set with thinking off (limit 4,096).

\paragraph{Engines.} All main runs used vLLM 0.34.0~\citep{kwon2023vllm} on single NVIDIA RTX PRO 6000 (96\,GB) or
A100 (80\,GB) GPUs. The greedy run on the 200 pilot items repeated the pilot, which had used Hugging Face transformers
5.23.0; we used this pair as a cross-check between engines. A response that reached the token limit was flagged as
truncated; a truncated response was also flagged as a loop when a 100-character segment from its end recurred at
least four times in its last 4,000 characters.

\subsection{Answer-preserving perturbations}

We applied three perturbations to all 1,273 MedQA test items, each with a fixed per-item seed. \emph{Shuffle}
permutes the options so that the correct option always moves to a different letter. \emph{NOTA-answer} replaces the
text of the correct option with ``None of the other answers'' (NOTA), which then becomes the correct answer, following
\citet{bedi2025nota}. \emph{NOTA-distractor} replaces a randomly chosen wrong option with NOTA; the correct
answer is unchanged. This last condition checks whether a model simply prefers NOTA. A model that has memorized
item-answer pairs should lose more than its base model under NOTA-answer, because the memorized answer is no longer
offered. Unlike Bedi et al., we did not have clinicians verify that NOTA was the only defensible answer after
substitution (see Limitations).

\subsection{Contamination probes}
\label{sec:probes}

Both probes compare MedGemma~2 E4B with Gemma~4 E4B on the same texts. Because the two models share a tokenizer and
pre-training, the difference reflects post-training. We applied the probes to four texts: the MedQA test set, a
random sample of 1,273 MedQA training items, the MMLU medical items, and a random sample of 1,273 MedXpertQA items.

\paragraph{Likelihood.} We computed each item's token log-probabilities for the question and options as plain text
without the chat template. We report the mean log-probability per token and the Min-20\% score, which averages the
lowest 20\% of token log-probabilities~\citep{shi2024mink}. The quantity of interest is the per-item difference
between MedGemma~2 and Gemma~4.

\paragraph{Option completion.} This is an instruction-free variant of TS-Guessing~\citep{deng2024tsguessing}. The
model sees the question stem and the options that precede a randomly chosen wrong option, and the text ends with that
option's letter (for example ``C.''). The model completes the line greedily (at most 48 tokens). We report exact
match with the masked option after normalization, and ROUGE-L F1 on word tokens.

\paragraph{Test versus train.} The key comparison is the MedGemma~2 $-$ Gemma~4 difference on MedQA test items
minus the same difference on MedQA training items. A model that saw the test items during post-training should show
a larger difference on test than on train. A model that saw only the training split should show the opposite. A
model that saw both splits in the same way would show no difference, so this comparison cannot rule out that case.

\subsection{Positive control}
\label{sec:pc}

A null probe result is informative only if the probe can detect contamination when it is present. We therefore
contaminated Gemma~4 E4B deliberately. The MedQA test set was split at random (seed 2026) into a ``seen'' half (636
items) and an ``unseen'' half (637 items). We trained low-rank adapters (LoRA~\citep{hu2022lora}; rank 16, $\alpha=32$,
dropout 0.05, learning rate $2\times10^{-4}$, batch size 4, 3 epochs, 477 steps) on the attention and MLP projections
of the language model (34.9\,M trainable parameters) using the seen half only, in two forms:
\begin{itemize}
\item \emph{Text exposure} (pretraining-style): question, options and ``Answer: X'' as plain text, with the loss on
all tokens. This mimics leaked items in a continued pre-training corpus.
\item \emph{Answer memorization} (SFT-style): the evaluation prompt as the user turn and ``Answer: X'' as the
assistant turn, with the loss on the answer only. This mimics leaked items in instruction tuning.
\end{itemize}
Adapters saved after epochs 1 and 3 were merged into the base weights and evaluated with the probes; the epoch-3
models were also evaluated for accuracy (card protocol, thinking off) on the original, shuffled and NOTA-answer items.
For each measure we report a difference-in-differences: the seen-half mean of (contaminated model $-$ base model)
minus the unseen-half mean of the same quantity. This removes the small, random difference in difficulty between the
two halves.

\subsection{Statistical analysis}

Accuracy counts unanswered items as wrong. All 95\% confidence intervals (CIs) are percentile intervals from 10,000
bootstrap resamples of items~\citep{efron1993bootstrap}. Differences between models are paired by item. For accuracy
differences we also report the exact McNemar test~\citep{mcnemar1947}. For H2 we computed a difference-in-differences:
the mean MedGemma~2 $-$ Gemma~4 difference over the three listed datasets minus the mean over the three non-listed
datasets, with datasets weighted equally and each dataset resampled independently. The perturbation interaction for H3
is [difference under perturbation] $-$ [difference on the original items], paired by item. Accuracy as a function of
token budget $B$ was computed from the 16,384-token runs as the share of items that finished within $B$ tokens and
were answered correctly. Because a response cut off before the answer has no extractable answer, and because sampling
with a fixed seed produces the same prefix whatever the limit, this matches what a run with limit $B$ would produce.
We did not correct for multiple comparisons. The pre-specified tests are H1--H5; the 26B comparison was a planned
stage without a pre-specified hypothesis, and it and other analyses are labelled
exploratory.

\subsection{Deviations from the pre-specified plan}
\label{sec:deviations}

\begin{itemize}
\item \textbf{Positive control added.} The positive control (Section~\ref{sec:pc}) was not in the original plan. It was
added on 5 December 2026, after the probe results showed no contamination signal, to measure what the probes can
detect.
\item \textbf{26B MedXpertQA added.} MedXpertQA was added to the 26B experiments on 5 December 2026, after the 4B
results showed the largest gain on this dataset.
\item \textbf{Answer extractor revised twice.} After inspecting outputs we added (v2) recognition of answers written
as \texttt{\textbackslash boxed\{X\}}, a form used by MedGemma~1.5, and (v3) recognition of a final line consisting of
an option letter followed by that option's text, a form occasionally produced by Gemma~4 with thinking on. All arms
were rescored from the stored outputs with v3. Relative to the answers recorded at run time, rescoring changed at
most 22 answers in any MedGemma~2 or Gemma~4 arm (Gemma~4, thinking on, MMLU-Pro health) and none in most arms.
Every changed answer had previously been unparseable, and no previously correct answer changed. The largest changes
were in Gemma~4's thinking-on arms, where rescoring could only raise Gemma~4's accuracy and so narrowed the
differences (for example, 12 of the 22 recovered MMLU-Pro answers were correct). For MedGemma~1.5, the v2 rule changed 485--613 answers in each MedQA arm.
\item \textbf{TS-Guessing replaced.} The planned instruction-based TS-Guessing probe was invalid for MedGemma~2, which
answered the question instead of filling in the masked option (exact match 0\% versus 3.2\% for Gemma~4). We replaced
it with the instruction-free option-completion probe described above.
\item \textbf{26B scope reduced.} The 26B probe results were discarded because both probes failed for this pair
(Section~\ref{sec:r4}), and MedXpertQA at 26B was run with thinking off only, for reasons of compute cost.
\item \textbf{Exploratory measure.} The error-reduction ratio reported in Section~\ref{sec:h2} was chosen after the
results were seen.
\end{itemize}

\begin{table}[t]
\centering\small
\caption{Pre-specified hypotheses and their status.}
\label{tab:hyp}
\begin{adjustbox}{max width=\textwidth}
\begin{tabular}{@{}p{0.6cm}p{6.6cm}p{7.2cm}@{}}
\toprule
& Hypothesis (specified 4 Dec 2026) & Status \\
\midrule
H1 & Under the card protocol, MedGemma~2 E4B exceeds Gemma~4 E4B on MedQA by about 8\pp. &
Supported with thinking on (+8.3\pp); smaller with thinking off (+4.8\pp). \\
H2 & The gain is larger on listed than on non-listed datasets (difference-in-differences $>0$). &
Not supported; the point estimate has the opposite sign. \\
H3 & Under answer-preserving perturbations, MedGemma~2 loses more than Gemma~4. &
Not supported; under NOTA-answer the gain grows. \\
H4 & MedGemma~2's thinking mode loops and truncates more often than Gemma~4's; card sampling reduces but does not
remove this. & Partly supported: collapse under greedy decoding; near zero truncation under card sampling. \\
H5 & MedGemma~2 reproduces masked MedQA test options more often than Gemma~4. &
Not supported; no exact-match difference, and test and train are indistinguishable. \\
-- & Scale (26B-A4B): a planned stage without a pre-specified hypothesis. &
Exploratory: no gain on MedQA, MMLU medical or MedXpertQA. \\
\bottomrule
\end{tabular}
\end{adjustbox}
\end{table}

\section{Results}

\subsection{R1: The card's MedQA comparison replicates}

On the full MedQA test set with thinking on, MedGemma~2 E4B answered 84.0\% of items correctly and Gemma~4 E4B
75.6\% (seed 1; Table~\ref{tab:main}). The difference was +8.3\pp{} (95\% CI 6.0 to 10.7; MedGemma~2 alone correct
on 168 items, Gemma~4 alone on 62; McNemar $p=1.8\times10^{-12}$), the same as the card's 8.3\pp{} (H1). With thinking
off the difference was +4.8\pp{} (2.6 to 7.0; $p=3.8\times10^{-5}$). Across three seeds the means were 83.5\% versus
75.9\% with thinking on and 80.8\% versus 75.9\% with thinking off; across seeds, each arm of MedGemma~2 and
Gemma~4 varied by at most 1.2\pp{} (Appendix Table~\ref{tab:seeds}). With thinking on, our accuracies were
1--2\pp{} above the card's for both models.

Thinking helped MedGemma~2 but not Gemma~4 on MedQA: Gemma~4 had the same mean accuracy with thinking on and off
(75.9\%), whereas MedGemma~2 gained 2.7\pp{} at the cost of about 5--6 times more tokens (median 3,445--3,553 versus
603--608 tokens per item).

\begin{figure}[t]
\centering
\includegraphics[width=\textwidth]{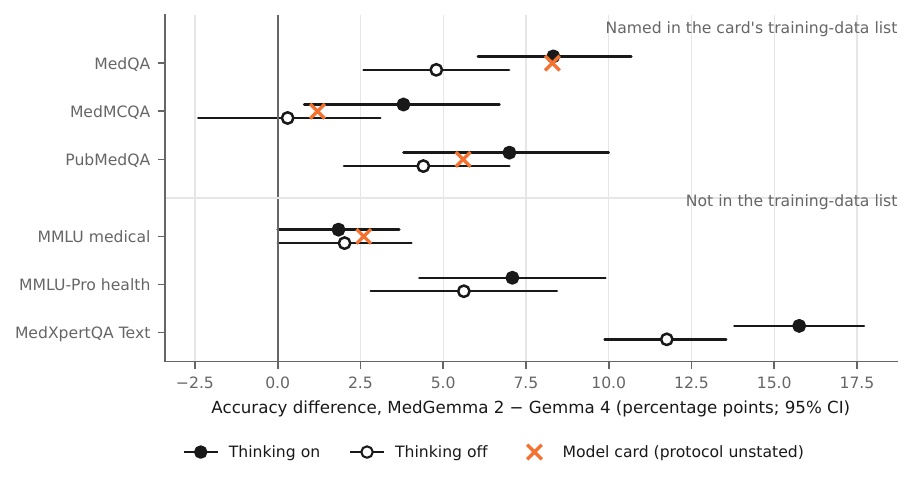}
\caption{MedGemma~2 E4B $-$ Gemma~4 E4B accuracy difference by dataset (card protocol, seed 1). Lines are paired
bootstrap 95\% CIs. Crosses mark the difference reported in the MedGemma~2 card; the card reports MMLU Med as an
evaluation result but does not name MMLU in its training-data list. The gain is not concentrated on the datasets named
in that list.}
\label{fig:gain}
\end{figure}

On the other listed datasets the differences were in the card's direction (Table~\ref{tab:main}, Figure~\ref{fig:gain}).
On MedMCQA the difference was +3.8\pp{} with thinking on and +0.3\pp{} with thinking off (card: +1.2\pp). On PubMedQA
it was +7.0\pp{} and +4.4\pp{} (card: +5.6\pp). On MMLU medical, which the card reports but does not list as a data
source, it was +1.8\pp{} and +2.0\pp{} (card: +2.6\pp). Both models scored 5--7\pp{} above their card values on
MMLU medical. The card does not name the subjects in its ``MMLU Med'', so its subject set may differ from ours. The
card reports macro accuracy; our pooled accuracies and subject-averaged accuracies differed by at most 0.4\pp.

MedGemma~1.5 scored 3.5\pp{} below its card value on MedQA (65.6\% over three seeds versus 69.1\%), 8.0\pp{} below
on MedMCQA and 10.0\pp{} below on PubMedQA, where it often answered with a single letter. It came close to its card on MMLU medical and
MedXpertQA. Because it is built on a different base model, we report it as a reference only.

\begin{table}[t]
\centering\footnotesize
\setlength{\tabcolsep}{3pt}
\caption{Accuracy (\%) under the card protocol (seed 1) and paired differences between MedGemma~2 E4B (MG2) and
Gemma~4 E4B (G4). ``On'' and ``off'' refer to thinking. MG~1.5: MedGemma~1.5 4B (no thinking mode). $k$: options per
item. Card: values reported in the MedGemma~2 model card (MMLU: ``MMLU Med'', macro accuracy, subject set not
stated); the card does not state the thinking setting or token limit.}
\label{tab:main}
\begin{adjustbox}{max width=\textwidth}\begin{tabular}{@{}lrr ccccc cc c@{}}
\toprule
 & & & \multicolumn{2}{c}{MedGemma 2 E4B} & \multicolumn{2}{c}{Gemma 4 E4B} & MG 1.5 & \multicolumn{2}{c}{$\Delta$ (MG2 $-$ G4), pp [95\% CI]} & Card \\
\cmidrule(lr){4-5}\cmidrule(lr){6-7}\cmidrule(lr){9-10}
Dataset & $n$ & $k$ & on & off & on & off & off & thinking on & thinking off & MG2 / G4 / MG1.5 \\
\midrule
\multicolumn{11}{@{}l}{\emph{Named in the MedGemma 2 card's training-data list}} \\
MedQA & 1,273 & 4 & 84.0 & 80.2 & 75.6 & 75.4 & 64.7 & +8.3 [+6.0, +10.7] & +4.8 [+2.6, +7.0] & 82.3 / 74.0 / 69.1 \\
MedMCQA & 1,000 & 4 & 65.5 & 62.4 & 61.7 & 62.1 & 51.8 & +3.8 [+0.8, +6.7] & +0.3 [$-$2.4, +3.1] & 63.8 / 62.6 / 59.8 \\
PubMedQA & 500 & 3 & 76.4 & 74.6 & 69.4 & 70.2 & 57.6 & +7.0 [+3.8, +10.0] & +4.4 [+2.0, +7.0] & 78.6 / 73.0 / 67.6 \\
\multicolumn{11}{@{}l}{\emph{Not in the training-data list (MMLU: card reports evaluation results only)}} \\
MMLU medical & 1,089 & 4 & 87.7 & 86.4 & 85.9 & 84.4 & 68.9 & +1.8 [+0.0, +3.7] & +2.0 [+0.0, +4.0] & 81.6 / 79.0 / 69.6 \\
MMLU-Pro health & 818 & 3--10 & 72.2 & 70.0 & 65.2 & 64.4 & 46.7 & +7.1 [+4.3, +9.9] & +5.6 [+2.8, +8.4] & -- \\
MedXpertQA Text & 2,450 & 10 & 35.2 & 30.9 & 19.5 & 19.2 & 16.1 & +15.8 [+13.8, +17.7] & +11.8 [+9.9, +13.6] & -- \\
\bottomrule
\end{tabular}
\end{adjustbox}
\end{table}

\subsection{R2: The gain depends strongly on the evaluation protocol}

\begin{figure}[t]
\centering
\includegraphics[width=\textwidth]{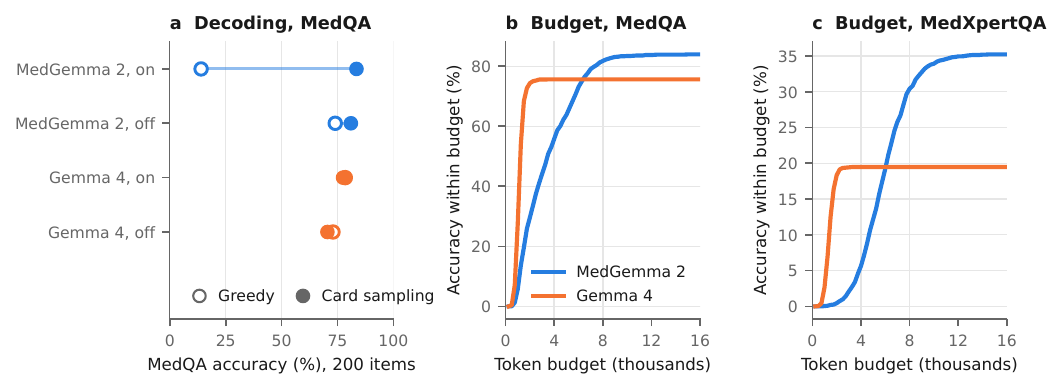}
\caption{Protocol sensitivity. (a) MedQA accuracy on the 200 pilot items with greedy decoding (open) and card
sampling (filled). Greedy decoding collapses MedGemma~2's thinking mode. (b, c) Accuracy within a token budget, thinking
on, card sampling (seed 1): the share of items finished within the budget and answered correctly. Gridlines at
4,096 and 8,192 tokens.}
\label{fig:protocol}
\end{figure}

\paragraph{Greedy decoding.} With greedy decoding, MedGemma~2's thinking mode collapsed (Table~\ref{tab:decoding},
Figure~\ref{fig:protocol}a). On the 200 pilot items its accuracy was 14.0\% (95\% CI 9.5 to 19.0), against 83.5\%
for the same model and items under card sampling. In all, 172 of 200 responses hit the 8,192-token limit, and 144 of
these ended in a detectable loop. The truncated items were not unusually hard: MedGemma~2 answered 80.8\% of them
correctly under card sampling. Gemma~4's thinking mode did not collapse (78.5\% greedy versus 77.5\% sampled). With
thinking off, greedy decoding was harmless: on the full test set MedGemma~2 scored 79.4\%, Gemma~4 74.9\% and
MedGemma~1.5 66.1\%, each within 1.5\pp{} of its card-protocol accuracy. Under card sampling, MedGemma~2's thinking
outputs on the full MedQA test set were almost never truncated (0, 0 and 2 of 1,273 items across the three seeds).
Thus H4 was only partly supported: loops are a product of greedy decoding.

\paragraph{Engine cross-check.} In the greedy runs on the 200 pilot items, vLLM and transformers agreed in accuracy
within 1.5\pp{} in all four arms (for example 14.0\% versus 12.5\% for MedGemma~2 with thinking on). They gave the
same answer on 85.5--94.5\% of items, although the generated texts diverged early: in bfloat16, greedy outputs are not
reproduced token-for-token across engines, but aggregate accuracy is.

\paragraph{Token budget.} MedGemma~2 thinks much longer than Gemma~4 at this size: median 3,445 versus 1,167 tokens
per MedQA item, and 6,251 versus 1,416 tokens per MedXpertQA item. The budget curves (Figure~\ref{fig:protocol}b,c)
show what this means for any deployment with a token limit. With a 4,096-token budget, MedGemma~2 with thinking on
would score 55.9\% on MedQA (57.7\% of items finished), well below Gemma~4's 75.6\%. On MedXpertQA it would score
5.6\% (12.7\% finished) against Gemma~4's 19.5\%. MedGemma~2 first exceeds Gemma~4's final accuracy at about 6,600
tokens on MedQA and 6,200 tokens on MedXpertQA. At 8,192 tokens, the lower end of the card's typical range for
thinking, its advantage is +6.1\pp{} on MedQA and +10.9\pp{} on MedXpertQA, against +8.3\pp{} and +15.8\pp{} at
16,384 tokens. Gemma~4 finished 97.3\% of MedQA items and 93.7\% of MedXpertQA items within 2,048 tokens. With
thinking off, MedGemma~2 reached 80.2\% on MedQA with a median of 608 tokens.

\begin{table}[t]
\centering\footnotesize
\setlength{\tabcolsep}{4pt}
\caption{Decoding protocol on the 200 MedQA pilot items (vLLM). Card sampling: limits 16,384 (thinking on) and
4,096 (off) tokens. Greedy: limits 8,192 and 1,024 tokens, as in the pilot. Trunc.: responses that reached the limit;
in parentheses, those flagged as loops.}
\label{tab:decoding}
\begin{adjustbox}{max width=\textwidth}\begin{tabular}{@{}ll ccc ccc@{}}
\toprule
 & & \multicolumn{3}{c}{Card sampling} & \multicolumn{3}{c}{Greedy} \\
\cmidrule(lr){3-5}\cmidrule(lr){6-8}
Model & Thinking & Acc. [95\% CI] & Trunc. & Med. tokens & Acc. [95\% CI] & Trunc. (loop) & Med. tokens \\
\midrule
MedGemma 2 E4B & on & 83.5 [78.0, 88.5] & 0 & 3,726 & 14.0 [9.5, 19.0] & 172 (144) & 8,192 \\
MedGemma 2 E4B & off & 81.0 [75.5, 86.5] & 2 & 615 & 74.0 [67.5, 80.0] & 37 (0) & 563 \\
Gemma 4 E4B & on & 77.5 [71.5, 83.0] & 0 & 1,168 & 78.5 [72.5, 84.0] & 0 (0) & 1,118 \\
Gemma 4 E4B & off & 70.5 [64.0, 76.5] & 0 & 592 & 73.0 [67.0, 79.0] & 18 (0) & 586 \\
\bottomrule
\end{tabular}
\end{adjustbox}
\end{table}

\subsection{R3: No sign that the gain comes from contamination}

\subsubsection{The gain is not confined to listed datasets (H2)}
\label{sec:h2}

The pre-specified difference-in-differences between listed and non-listed datasets was $-$1.9\pp{} (95\% CI $-$3.9
to 0.2) with thinking on and $-$3.3\pp{} ($-$5.2 to $-$1.4) with thinking off (Table~\ref{tab:h2}). The sign is the
opposite of the hypothesis: the gain was, if anything, larger on datasets the card does not name. The largest single
gain was on MedXpertQA, a hard 10-option benchmark: 35.2\% versus 19.5\% (+15.8\pp, 13.8 to 17.7) with thinking on.
MedGemma~2 E4B's 35.2\% is above the 23.7\% that the MedGemma~1.5 card reports for the 27B MedGemma~1 model on this
benchmark~\citep{medgemma15card}, although the protocols may differ. MedXpertQA dominates the non-listed mean; without it, the difference-in-differences
was +1.9\pp{} ($-$0.4 to 4.2) and $-$0.7\pp{} ($-$2.9 to 1.5), neither distinguishable from zero. H2 was not supported.

Within MedXpertQA (thinking on), the gain was larger on items labelled as reasoning (+17.2\pp, 14.9 to 19.6;
$n=1{,}782$) than on items labelled as understanding (+10.5\pp, 6.8 to 14.2; $n=542$). By task, it was larger for
diagnosis (+18.6\pp) and treatment (+16.5\pp) than for basic science (+10.4\pp).

As an exploratory check, we expressed each difference as a share of Gemma~4's errors removed. By this measure MedQA
stood out with thinking on (34\%, against 10--23\% on the other five datasets) and with thinking off (19\% against
1--16\%). Together with the likelihood results below, this is compatible with a modest MedQA-specific excess. But the
measure was chosen after the results were seen, and it rests on a single dataset.

\begin{table}[t]
\centering\small
\caption{Pre-specified H2 test. Mean MedGemma~2 $-$ Gemma~4 accuracy difference (pp) over listed datasets (MedQA,
MedMCQA, PubMedQA) and non-listed datasets (MMLU medical, MMLU-Pro health, MedXpertQA), equally weighted, and their
difference with bootstrap 95\% CI.}
\label{tab:h2}
\begin{adjustbox}{max width=\textwidth}\begin{tabular}{@{}l ccc@{}}
\toprule
Comparison & Mean $\Delta$, listed & Mean $\Delta$, not listed & Difference-in-differences [95\% CI] \\
\midrule
Thinking on, all six datasets & +6.4 & +8.2 & $-$1.9 [$-$3.9, +0.2] \\
Thinking off, all six datasets & +3.2 & +6.5 & $-$3.3 [$-$5.2, $-$1.4] \\
Thinking on, MedXpertQA excluded & +6.4 & +4.5 & +1.9 [$-$0.4, +4.2] \\
Thinking off, MedXpertQA excluded & +3.2 & +3.8 & $-$0.7 [$-$2.9, +1.5] \\
\bottomrule
\end{tabular}
\end{adjustbox}
\end{table}

\subsubsection{The gain grows when the answer is replaced by NOTA (H3)}

\begin{figure}[t]
\centering
\includegraphics[width=0.95\textwidth]{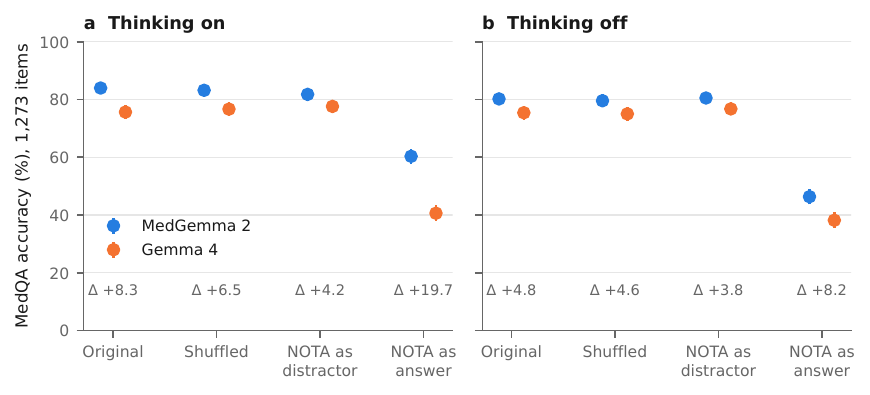}
\caption{MedQA accuracy under perturbations, with 95\% CIs. $\Delta$: MedGemma~2 $-$ Gemma~4 in percentage points.
Replacing the correct option with NOTA hurts all models, but MedGemma~2's advantage grows.}
\label{fig:perturb}
\end{figure}

Shuffling the options changed nothing (Table~\ref{tab:perturb}, Figure~\ref{fig:perturb}). The interaction was
$-$1.8\pp{} ($-$4.6 to 0.9) with thinking on and $-$0.2\pp{} with thinking off, so there was no sign of memorized
answer letters or positions in any model.

Replacing the correct option with NOTA cost every model 24--37\pp. A large part of MedQA accuracy therefore rests on
recognizing the correct option among those offered, for all models. MedGemma~2 lost less than Gemma~4: its advantage
grew from +8.3\pp{} to +19.7\pp{} with thinking on (interaction +11.4\pp, 7.7 to 15.0) and from +4.8\pp{} to +8.2\pp{}
with thinking off (interaction +3.4\pp, $-$0.1 to 6.8). H3 was not supported; the effect went in the opposite
direction. On these items MedGemma~2 also thought longer (median 5,603 versus 3,445 tokens).

The NOTA-distractor condition shows that this is not a general preference for NOTA. When NOTA was a wrong option,
the models chose it on 6.6--8.2\% of items (MedGemma~2 with thinking on 8.2\%, Gemma~4 with thinking on 7.1\%). With
thinking on, MedGemma~2 was slightly more willing to reject the offered options: it lost 2.2\pp{} when NOTA replaced
a distractor, whereas Gemma~4 gained 2.0\pp{} (interaction $-$4.2\pp, $-$7.0 to $-$1.4). The net effect of this
greater scepticism is clearly positive.

\begin{table}[t]
\centering\footnotesize
\setlength{\tabcolsep}{4pt}
\caption{MedQA accuracy (\%) under answer-preserving perturbations (1,273 items, card protocol, seed 1). Interaction:
[MG2 $-$ G4 under the perturbation] $-$ [MG2 $-$ G4 on the original items], paired by item, with bootstrap 95\% CI.}
\label{tab:perturb}
\begin{adjustbox}{max width=\textwidth}\begin{tabular}{@{}l ccc ccc c@{}}
\toprule
 & \multicolumn{3}{c}{Thinking on} & \multicolumn{3}{c}{Thinking off} & MG 1.5 \\
\cmidrule(lr){2-4}\cmidrule(lr){5-7}
Condition & MG2 & G4 & Interaction, pp [95\% CI] & MG2 & G4 & Interaction, pp [95\% CI] & off \\
\midrule
Original & 84.0 & 75.6 & -- & 80.2 & 75.4 & -- & 64.7 \\
Options shuffled & 83.2 & 76.7 & $-$1.8 [$-$4.6, +0.9] & 79.6 & 75.0 & $-$0.2 [$-$2.9, +2.5] & 64.4 \\
NOTA replaces a distractor & 81.8 & 77.6 & $-$4.2 [$-$7.0, $-$1.4] & 80.5 & 76.7 & $-$1.0 [$-$3.8, +1.7] & 68.3 \\
NOTA replaces the answer & 60.3 & 40.6 & +11.4 [+7.7, +15.0] & 46.3 & 38.2 & +3.4 [$-$0.1, +6.8] & 28.3 \\
\bottomrule
\end{tabular}
\end{adjustbox}
\end{table}

\subsubsection{Probes show no item-level memorization (H5)}

Medical post-training made all four texts more probable (Table~\ref{tab:probes}). The mean per-token log-probability
rose by 0.33 nats on MedQA test and train items and by 0.22--0.23 nats on MMLU medical and MedXpertQA items; it
rose for 99\% of MedQA items. The larger rise on MedQA suggests familiarity with this dataset's style (long USMLE case
vignettes) or distribution. It does not point to the test items themselves: the rise was the same on test and training
items (test $-$ train: +0.002 nats, 95\% CI $-$0.009 to 0.013; Min-20\%: +0.015, $-$0.023 to 0.053). Familiarity also
does not explain the accuracy gains: MedXpertQA and MMLU medical showed similar likelihood rises (+0.23 and +0.22
nats) but very different accuracy gains (+15.8\pp{} and +1.8\pp).

Option completion was rare for both models: exact match ranged from 2.5\% to 6.9\%, with no difference between the
models on any text. MedGemma~2's completions were slightly closer to the masked option by ROUGE-L (+0.009 to +0.022),
in line with the general rise in likelihood. The test $-$ train contrast in exact match was +1.4\pp{} (0.2 to 2.7),
which points weakly towards test exposure. It was not robust: it disappeared for masked options longer than 20
characters (+0.7\pp, $-$0.4 to 1.8) and in ROUGE-L, and it rested on few items (on test items 20 options were found
only by MedGemma~2 and 12 only by Gemma~4; on training items 11 and 21). The options found were short terms that can
be guessed from the differential diagnosis, such as drug or disease names. H5 was not supported.

\begin{table}[t]
\centering\footnotesize
\setlength{\tabcolsep}{3pt}
\caption{Contamination probes, MedGemma~2 E4B (MG2) $-$ Gemma~4 E4B (G4), per item. Likelihood: question and options
as plain text, nats per token. $\Delta>0$: share of items with higher likelihood under MG2. Option completion: exact
match (EM) and ROUGE-L with a masked wrong option. Bootstrap 95\% CIs.}
\label{tab:probes}
\begin{adjustbox}{max width=\textwidth}\begin{tabular}{@{}l c ccc ccc@{}}
\toprule
 & & \multicolumn{3}{c}{Likelihood, $\Delta$ (MG2 $-$ G4)} & \multicolumn{3}{c}{Option completion} \\
\cmidrule(lr){3-5}\cmidrule(lr){6-8}
Text & Listed & Mean log-p [95\% CI] & Min-20\% log-p [95\% CI] & $\Delta>0$ & EM, MG2 / G4 (\%) & $\Delta$ EM, pp [95\% CI] & $\Delta$ ROUGE-L [95\% CI] \\
\midrule
MedQA test & yes & +0.334 [+0.327, +0.342] & +0.944 [+0.917, +0.970] & 99\% & 3.8 / 3.1 & +0.6 [$-$0.2, +1.5] & +0.022 [+0.011, +0.033] \\
MedQA train & yes & +0.333 [+0.325, +0.340] & +0.929 [+0.902, +0.956] & 99\% & 3.5 / 4.2 & $-$0.8 [$-$1.6, +0.1] & +0.011 [+0.000, +0.022] \\
MMLU medical & no & +0.218 [+0.204, +0.231] & +0.658 [+0.608, +0.708] & 83\% & 6.9 / 6.5 & +0.4 [$-$0.7, +1.6] & +0.009 [$-$0.003, +0.023] \\
MedXpertQA & no & +0.230 [+0.223, +0.238] & +0.638 [+0.610, +0.667] & 94\% & 2.5 / 2.5 & +0.0 [$-$0.9, +0.9] & +0.017 [+0.005, +0.028] \\
\bottomrule
\end{tabular}
\end{adjustbox}
\end{table}

\subsubsection{Positive control: probes and NOTA detect different kinds of contamination}

Deliberate contamination worked. The training loss on the seen half fell from 3.01 to 0.68 for text exposure and
from 5.42 to 0.008 for answer memorization after three epochs, while the unseen-half loss stayed high or rose
(Appendix Table~\ref{tab:loss}). The answer-memorization model answered 99.4\% of seen items correctly, against 61.5\%
of unseen items (base model: 73.1\% and 74.9\%).

\begin{figure}[t]
\centering
\includegraphics[width=0.8\textwidth]{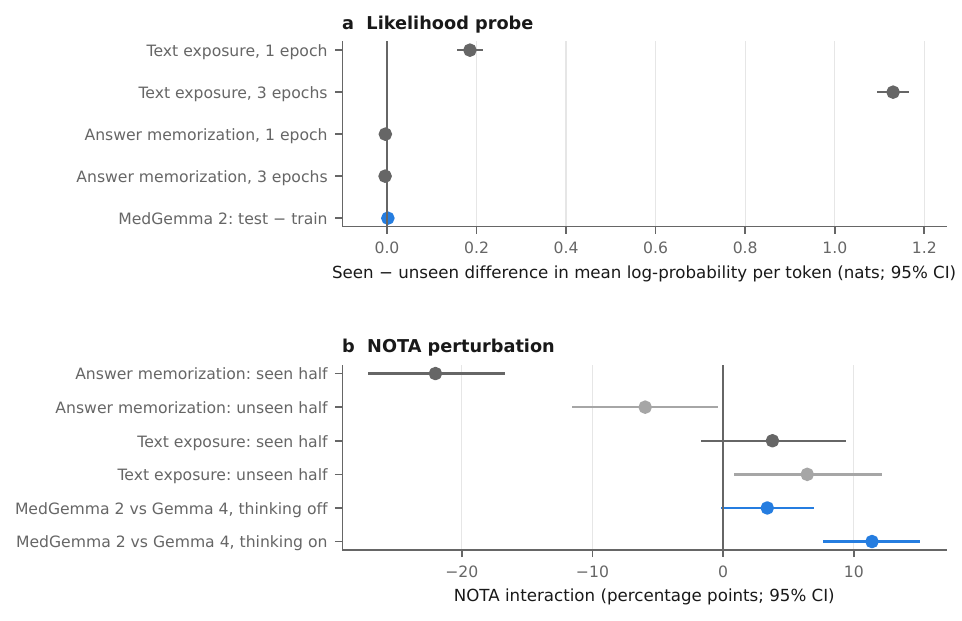}
\caption{Positive control. (a) Likelihood probe: seen $-$ unseen difference for the contaminated models, and
MedGemma~2's MedQA test $-$ train difference (relative to Gemma~4). (b) NOTA-answer interaction on the seen and unseen
halves of the contaminated models, and for MedGemma~2 versus Gemma~4 on all items. Answer memorization produces a
strongly negative interaction on seen items; MedGemma~2 shows a positive one.}
\label{fig:pc}
\end{figure}

The two families of checks were sensitive to different kinds of contamination (Table~\ref{tab:pc},
Figure~\ref{fig:pc}):
\begin{itemize}
\item \textbf{The probes detected text exposure.} After one epoch the likelihood probe separated the seen from the
unseen half clearly (difference-in-differences +0.185 nats, 0.160 to 0.211). Option completion detected text exposure
only after three epochs (+0.335 exact match, against +0.014 after one epoch).
\item \textbf{The probes missed answer memorization.} The memorization model knew almost every seen item
(accuracy difference-in-differences +0.396), yet all four probe measures stayed at zero (absolute value at most
0.016). The question text was never part of the loss, so its likelihood and completion did not change. A null probe
result is therefore not evidence against contamination introduced through instruction tuning.
\item \textbf{Shuffling did not detect answer memorization.} The memorization model still answered 94.0\% of seen
items correctly after shuffling, and its interaction did not differ between halves (+0.003). Although it was trained
to output only a letter, it had learned the content of the correct option. Our null shuffle result for MedGemma~2
therefore rules out only pure letter or position memorization.
\item \textbf{NOTA-answer detected answer memorization.} When the correct option was replaced by NOTA, the
memorization model's advantage over the base model on the seen half fell from +26.3\pp{} to +4.2\pp{} (interaction
$-$22.0\pp, $-$27.0 to $-$16.8), against $-$6.0\pp{} on the unseen half, a difference of $-$16.0\pp{} ($-$23.4 to
$-$8.4). Neither perturbation detected text exposure.
\end{itemize}

What does this mean for MedGemma~2? For text exposure, the upper end of MedGemma~2's test $-$ train likelihood
difference (0.013 nats) is about one fifteenth of the one-epoch positive-control effect (0.185). Had MedGemma~2 seen the
MedQA test items, but not the training items, as text at even this dose, the probe would very likely have shown it. For
answer memorization, MedGemma~2's NOTA interaction was positive (+3.4\pp{} with thinking off, +11.4\pp{} with thinking
on), the opposite sign of the memorization signature ($-$22.0\pp). A rough calculation makes this concrete. If all of
MedGemma~2's +4.8\pp{} thinking-off advantage came from memorization of the kind in our control, with a gain of
+26.3\pp{} per memorized item, about 18\% of items would be memorized. With no interaction on the other items, the
expected overall NOTA interaction would be about $-$4\pp. We observed +3.4\pp{} (lower 95\% bound $-$0.1\pp). The data
are therefore incompatible with most of the gain coming from this kind of memorization; a small memorized share cannot
be excluded without further assumptions.

\begin{table}[t]
\centering\footnotesize
\setlength{\tabcolsep}{4pt}
\caption{Positive control: Gemma~4 E4B deliberately contaminated with 636 MedQA test items. Entries are
difference-in-differences, [seen-half mean of (contaminated $-$ base)] $-$ [unseen-half mean of (contaminated $-$
base)], with bootstrap 95\% CI. Likelihood in nats per token; exact match, ROUGE-L and accuracy as proportions.
Accuracy was measured for the epoch-3 models only (card protocol, thinking off). Last row: difference between halves in
the NOTA interaction of Table~\ref{tab:perturb}, with the base model in place of Gemma~4.}
\label{tab:pc}
\begin{adjustbox}{max width=\textwidth}\begin{tabular}{@{}l cccc@{}}
\toprule
 & \multicolumn{2}{c}{Text exposure (pretraining-style)} & \multicolumn{2}{c}{Answer memorization (SFT-style)} \\
\cmidrule(lr){2-3}\cmidrule(lr){4-5}
Measure & 1 epoch & 3 epochs & 1 epoch & 3 epochs \\
\midrule
Likelihood, mean log-p & +0.185 [+0.160, +0.211] & +1.130 [+1.096, +1.164] & $-$0.004 [$-$0.014, +0.007] & $-$0.004 [$-$0.016, +0.007] \\
Likelihood, Min-20\% log-p & +0.652 [+0.576, +0.727] & +4.211 [+4.107, +4.316] & $-$0.004 [$-$0.043, +0.034] & +0.004 [$-$0.037, +0.046] \\
Completion, exact match & +0.014 [$-$0.008, +0.036] & +0.335 [+0.294, +0.376] & $-$0.016 [$-$0.036, +0.003] & +0.000 [$-$0.019, +0.019] \\
Completion, ROUGE-L & +0.024 [$-$0.003, +0.051] & +0.343 [+0.302, +0.383] & $-$0.015 [$-$0.039, +0.009] & $-$0.005 [$-$0.029, +0.019] \\
Accuracy, original & -- & +0.082 [+0.031, +0.130] & -- & +0.396 [+0.343, +0.449] \\
Accuracy, shuffled & -- & +0.115 [+0.064, +0.165] & -- & +0.399 [+0.343, +0.456] \\
Accuracy, NOTA replaces answer & -- & +0.055 [$-$0.005, +0.115] & -- & +0.236 [+0.173, +0.298] \\
\midrule
\multicolumn{5}{@{}l}{\emph{NOTA interaction (as in Table~\ref{tab:perturb}), seen half $-$ unseen half}} \\
NOTA interaction difference & -- & $-$0.027 [$-$0.102, +0.052] & -- & $-$0.160 [$-$0.234, $-$0.084] \\
\bottomrule
\end{tabular}
\end{adjustbox}
\end{table}

\subsection{R4: No gain at 26B}
\label{sec:r4}

\begin{figure}[t]
\centering
\includegraphics[width=0.72\textwidth]{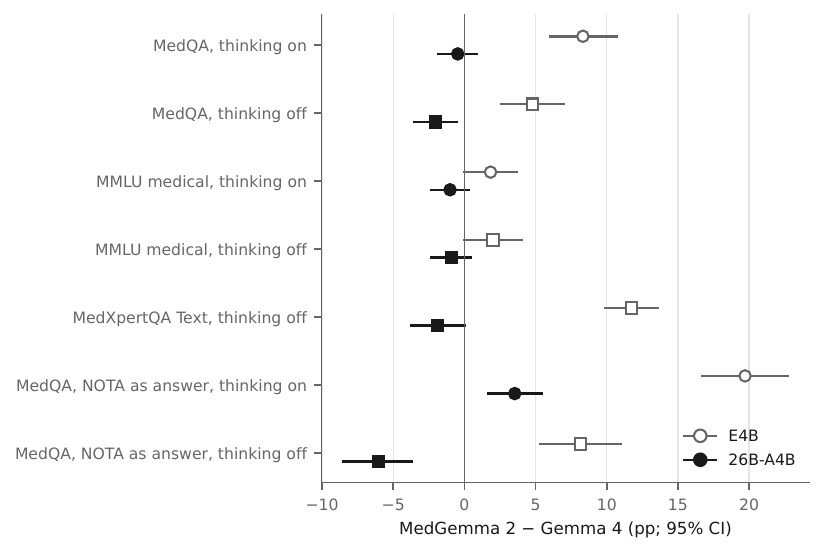}
\caption{MedGemma~2 $-$ Gemma~4 difference at E4B (open) and 26B-A4B (filled), with 95\% CIs; circles thinking on,
squares thinking off.}
\label{fig:scale}
\end{figure}

At 26B-A4B, medical post-training brought no gain on MedQA, MMLU medical or MedXpertQA (Table~\ref{tab:26b},
Figure~\ref{fig:scale}). With thinking
on, MedGemma~2 scored 92.9\% and Gemma~4 93.4\% (difference $-$0.5\pp, $-$1.8 to 0.9; $p=0.57$; MedGemma~2 alone
correct on 35 items, Gemma~4 alone on 41). With thinking off, MedGemma~2 was behind: 89.6\% versus 91.6\% ($-$2.0\pp,
$-$3.5 to $-$0.5; $p=0.010$; 35 versus 61 items). Neither model's outputs were truncated with thinking on. At this size
the thinking-length pattern reversed: MedGemma~2 thought less than Gemma~4 (median 1,965 versus 3,288 tokens). Thinking
added 3.3\pp{} for MedGemma~2 and 1.8\pp{} for Gemma~4.
MMLU medical showed the same pattern: 92.8\% versus 93.8\% with thinking on ($-$1.0\pp, $-$2.3 to 0.3; $p=0.14$)
and 91.7\% versus 92.7\% with thinking off ($-$0.9\pp, $-$2.3 to 0.5; $p=0.23$), against +1.8\pp{} and +2.0\pp{}
at E4B. MedGemma~2 again thought less than Gemma~4 (median 1,098 versus 1,859 tokens).

On MedQA and MMLU medical a ceiling effect is possible. With thinking on, both models were wrong on only 49 MedQA
items (3.8\%) and 49 MMLU medical items (4.5\%), and in an expert re-annotation of MedQA, 7.4\% of questions were
judged unfit for evaluation because they lacked key information, had incorrect answers or admitted several
interpretations~\citep{saab2024medgemini}. A ceiling cannot explain MedXpertQA, where accuracy is far from it.
With thinking off, the only setting run on MedXpertQA at 26B (for compute cost), MedGemma~2 scored 43.5\% and
Gemma~4 45.4\% ($-$1.9\pp, $-$3.7 to 0.0; $p=0.051$; MedGemma~2 alone correct on 242 items, Gemma~4 alone on 288),
against +11.8\pp{} in the same setting at E4B. By task, the difference was $-$3.3\pp{} for diagnosis ($-$6.2 to
$-$0.6), $-$0.5\pp{} for treatment and $-$1.1\pp{} for basic science.
The disappearance of the gain at 26B is therefore not only a ceiling effect.

\paragraph{NOTA at 26B.} With thinking on, the 26B pair behaved like the E4B pair, but less strongly. Replacing the
correct option with NOTA turned a null difference into a MedGemma~2 advantage of +3.5\pp{} (81.2\% versus 77.7\%;
interaction +4.0\pp, 1.7 to 6.3), about a third of the E4B interaction. With thinking off, the interaction was
negative ($-$4.0\pp, $-$6.8 to $-$1.3): MedGemma~2 fell from 89.6\% to 67.4\% and Gemma~4 from 91.6\% to 73.4\%.
This has the same sign as the memorization signature of the positive control, but we do not read it as evidence of
memorization, for two reasons. First, there is no gain to explain: at 26B MedGemma~2 is already behind Gemma~4 on the
original items. Second, a lower tendency to choose NOTA would produce the same pattern; in the positive control,
instruction tuning lowered the NOTA interaction on unseen items as well ($-$6.0\pp). The NOTA-distractor condition
that would separate these explanations was not run at 26B. Thinking mattered more under NOTA: it added 13.8\pp{} for
MedGemma~2 (median 3,776 tokens) and 4.3\pp{} for Gemma~4 (median 5,988 tokens).

\paragraph{Probes at 26B.} The likelihood and option-completion probes failed for the 26B pair and are not
reported. Without the chat template, Gemma~4 26B-A4B assigned a mean log-probability of about $-$10 nats per token to
MedQA text (against $-$3.0 for Gemma~4 E4B), and both 26B models produced degenerate completions (repetitions,
tokens from unrelated languages, empty outputs). Tokenization matched the E4B models, and the same models scored
above 92\% on MedQA with the chat template, so the failure is specific to the template-free path. Whether it lies in
the 26B instruction-tuned models or in the inference engine's template-free scoring for this architecture remains
to be checked.

\begin{table}[t]
\centering\footnotesize
\setlength{\tabcolsep}{4pt}
\caption{26B-A4B pair (card protocol, seed 1). $\Delta$ E4B: the corresponding E4B difference
(Tables~\ref{tab:main} and~\ref{tab:perturb}). NOTA as answer: the 1,273 MedQA items with the correct option replaced
by NOTA. Median tokens per item.}
\label{tab:26b}
\begin{adjustbox}{max width=\textwidth}\begin{tabular}{@{}ll cc c c r r@{}}
\toprule
Dataset & Thinking & MG2 26B & G4 26B & $\Delta$ 26B, pp [95\% CI] & McNemar $p$ & $\Delta$ E4B, pp & Med. tokens MG2 / G4 \\
\midrule
MedQA & on & 92.9 & 93.4 & $-$0.5 [$-$1.8, +0.9] & 0.57 & +8.3 & 1,965 / 3,288 \\
MedQA & off & 89.6 & 91.6 & $-$2.0 [$-$3.5, $-$0.5] & 0.010 & +4.8 & 377 / 405 \\
MMLU medical & on & 92.8 & 93.8 & $-$1.0 [$-$2.3, +0.3] & 0.14 & +1.8 & 1,098 / 1,859 \\
MMLU medical & off & 91.7 & 92.7 & $-$0.9 [$-$2.3, +0.5] & 0.23 & +2.0 & 303 / 351 \\
MedXpertQA Text & off & 43.5 & 45.4 & $-$1.9 [$-$3.7, +0.0] & 0.051 & +11.8 & 435 / 492 \\
MedQA, NOTA as answer & on & 81.2 & 77.7 & +3.5 [+1.6, +5.4] & $3.8\times10^{-4}$ & +19.7 & 3,776 / 5,988 \\
MedQA, NOTA as answer & off & 67.4 & 73.4 & $-$6.0 [$-$8.5, $-$3.7] & $5.7\times10^{-7}$ & +8.2 & 400 / 467 \\
\bottomrule
\end{tabular}
\end{adjustbox}
\end{table}

\section{Discussion}

\subsection{Principal findings}

The MedGemma~2 card's central text result replicated in an independent evaluation with pre-specified hypotheses. At 4B, medical
post-training raised MedQA accuracy by 8.3\pp{} over the base model with thinking on, exactly as reported. Several
checks found no sign that this gain comes from contamination. It was not larger on datasets that the card names as
data sources; it was largest on MedXpertQA, a hard benchmark the card does not mention. It grew rather than shrank
when the correct option was replaced by NOTA, the perturbation that our positive control showed to be sensitive to
memorized answers. And neither probe showed item-level memorization of the MedQA test set, although the likelihood
probe was sensitive enough to detect a single epoch of text exposure.

The gain is, however, fragile with respect to the evaluation protocol. Under greedy decoding, the default in many
evaluation tools, MedGemma~2's thinking mode loops and scores 14\%. Below about 6,000 thinking tokens, MedGemma~2 with
thinking on is worse than its own base model on both MedQA and MedXpertQA. And at 26B the gain disappears on all three
benchmarks we tested, including MedXpertQA. A
single headline number such as ``82.3\% versus 74.0\%'' hides all three facts.

\subsection{Why comparing with the base model matters}

Most contamination analyses must decide whether a model saw a benchmark at all, which is hard for models trained on
web-scale data~\citep{sainz2023trouble,xu2024survey,duan2024mia}. Comparing a post-trained model with its own base
model asks a narrower and more tractable question: did the post-training step add benchmark-specific advantage? Shared
pre-training exposure cancels in the difference, the probes become paired comparisons on identical tokens, and the
listed and non-listed datasets provide a within-study control. This design is available whenever a developer releases
a domain model together with, or on top of, an open base model, as is common for medical models. We suggest that
developers report the base-model comparison under a fully specified protocol, and that independent evaluators use it
as the primary contrast.

\subsection{Probes and perturbations measure different things}

Our positive control gives a concrete answer to a common worry about contamination probes~\citep{duan2024mia}. Text-based
probes, such as likelihood and its Min-K\% variants~\citep{shi2024mink}, completion probes such as
TS-Guessing~\citep{deng2024tsguessing}, and related methods~\citep{golchin2024timetravel,oren2024proving}, detect exposure
to the text of benchmark items. They cannot detect contamination in which the model learns the answer without the loss
touching the question text, as in instruction tuning on question-answer pairs. Answer-level perturbations such as NOTA
substitution~\citep{bedi2025nota} have the opposite profile. Option shuffling, often used as a contamination
check~\citep{zheng2024selectors,pezeshkpour2024order}, detected neither kind in our control, because the memorizing
model learned option content rather than letters. We therefore recommend probes and NOTA-type perturbations together,
calibrated with a positive control where possible; a null result from either family alone should not be read as
evidence of no contamination.

\subsection{Protocol reporting}

The card states the sampling parameters but not whether thinking was on or what the token limit was. Our results show
that both choices change the conclusion. The greedy collapse is consistent with reports that greedy decoding of
long-output reasoning models produces repetition~\citep{deepseek2025r1}. It matters in practice because many evaluation
harnesses decode greedily by default. The budget effect matters for the deployments that the E4B model is designed for:
edge and local use, where memory, latency and token limits are tight~\citep{toksoz2026sqlora}. On MedQA, MedGemma~2 with thinking off achieved 80.2\%
with a median of about 600 tokens, more accurate than Gemma~4 with thinking on and roughly six times cheaper than
MedGemma~2 with thinking on. We recommend that medical model evaluations report the thinking setting, the token
limit, the decoding settings and the error breakdown (wrong, unanswered, truncated, looping), and, for reasoning
models, accuracy as a function of token budget.

\subsection{The 26B result}

The card presents MedGemma~2 26B-A4B for hospital and private-cloud deployment but reports no text
question-answering results for it~\citep{medgemma2card}. On MedQA, MMLU medical and MedXpertQA we found no gain, and
on MedQA a small loss with thinking off. With thinking on, the NOTA perturbation again favoured MedGemma~2, but by a
third as much as at E4B. A ceiling may contribute on MedQA and MMLU medical, where the base model is at 92--94\%, but
not on MedXpertQA, where it is at 45\%. Our data cannot say why the gain disappears. The text question-answering
post-training may have been tuned at 4B, the only size for which the card reports text results; the larger base
model may already carry most of the relevant medical knowledge; or post-training of the 26B model may have emphasized
the agentic and multimodal tasks for which the card does report 26B results. Users of the 26B model should not assume
that the 4B text gains transfer.

\subsection{Limitations}

\begin{itemize}
\item \textbf{Scope.} We evaluated English multiple-choice text questions only. We did not evaluate images, agentic
tasks, quantized models, other languages or open-ended clinical tasks, and benchmark accuracy is not evidence of
clinical utility or safety.
\item \textbf{Prompt and seeds.} We used one prompt per dataset type and one sampling seed outside MedQA. On MedQA the
three seeds varied by at most 1.2\pp{} per arm for MedGemma~2 and Gemma~4 (1.5\pp{} for MedGemma~1.5). MedGemma~1.5's shortfall against its card suggests that prompt format
matters for some models; it does not affect the controlled comparison, which uses the same prompt for both models.
\item \textbf{NOTA validity.} Unlike \citet{bedi2025nota}, who found that 68 of 100 substituted MedQA items
were valid after clinician review, we did not verify substituted items. Some items may have a defensible alternative
once the correct option is removed. This inflates the absolute accuracy drops, but it affects both models on the same
items; the interaction could still be biased if item validity interacts with model behaviour.
\item \textbf{Positive control.} The contamination dose was high (636 items, three epochs, LoRA at a high learning
rate), so the control shows sensitivity at that dose, not a detection limit. Real leakage may be a single pass within a
large training mixture. The control used ``Answer: X'' targets; contamination through rationale-style
(chain-of-thought) instruction data may leave different traces. Accuracy in the control was measured with thinking off
only. The memorization model also lost 13\pp{} on unseen items, a sign of overfitting.
\item \textbf{26B coverage.} The contamination probes could not be applied to the 26B pair (Section~\ref{sec:r4}),
and the NOTA-distractor control and MedXpertQA with thinking on were not run at 26B.
\item \textbf{What the probes cannot see.} If MedGemma~2 saw the MedQA test and training splits in the same way, the
test $-$ train comparison cannot detect it. The datasets we call ``not listed'' may still have entered post-training
through data not named in the card, including the synthetic data the card mentions.
\item \textbf{Pre-specification.} The hypotheses were recorded in an internal, dated plan rather than in a public
registry, so their timing cannot be verified independently; the plan is available from the authors on request.
\item \textbf{Post hoc changes.} The answer extractor was revised twice after inspecting outputs, and the positive
control and the 26B MedXpertQA runs were added after earlier results. All changes are listed in
Section~\ref{sec:deviations}, and all arms were rescored with the final extractor.
\item \textbf{Numerics.} Inference in bfloat16 is not bitwise reproducible across engines; we report aggregate
agreement between vLLM and transformers rather than identical outputs.
\end{itemize}

\section{Conclusions}

In an independent audit against its own base model, with hypotheses specified in advance, MedGemma~2 E4B's medical text gains replicated,
extended beyond the datasets named in its card, grew under an answer-level perturbation and showed no item-level
memorization, using checks whose sensitivity we verified with a positive control. The same gains depended on
decoding and token budget and were absent at 26B, including on MedXpertQA, where accuracy is far from the ceiling. Evaluations of medical post-trained models should
compare them with their own base models, report the full decoding protocol, and combine text probes with answer-level
perturbations.

\section*{Declarations}

\paragraph{Data and code availability.} All datasets are public (Appendix~\ref{app:data}), and all model
revisions are listed in Table~\ref{tab:models}. The per-item results of all runs (extracted answers, correctness, token counts, probe values and the
positive-control split) and a script that recomputes the main results are available on Zenodo~\citep{toksoz2026data}
(\url{https://doi.org/10.5281/zenodo.24876261}). The evaluation code, the dated analysis plan and the
raw model outputs (about 1.2\,GB, including reasoning traces) are available from the corresponding author on
reasonable request.
MedGemma weights are subject to the Health AI Developer Foundations terms of use.

\paragraph{Use of generative AI.} The research question and the idea of auditing MedGemma~2 against its own base
model came from the authors. An AI assistant (Claude, Anthropic) was used solely for grammar and text editing. The
authors reviewed all text and take full responsibility for the content.

\paragraph{Competing interests.} The authors declare no competing interests.

\paragraph{Funding.} This work received no external funding.

\paragraph{Author contributions.} G\"ultekin I\c{s}\i k: Conceptualization, Methodology, Supervision, Writing -- original draft, Writing -- review \& editing. Seda Bayat Toks\"oz: Methodology, Writing -- original draft, Writing -- review \& editing. Both authors read and approved the final manuscript.

\clearpage
\bibliographystyle{unsrtnat}
\bibliography{refs}

@misc{medgemma2card,
  author       = {{Google}},
  title        = {{MedGemma 2} model card ({google/medgemma-2-E4B-it} and {google/medgemma-2-26B-A4B-it})},
  howpublished = {Hugging Face, \url{https://huggingface.co/google/medgemma-2-E4B-it}},
  year         = {2026},
  note         = {Initial release 3 December 2026; accessed 5 December 2026}
}

@misc{medgemma15card,
  author       = {{Google}},
  title        = {{MedGemma 1.5} model card ({google/medgemma-1.5-4b-it})},
  howpublished = {Hugging Face, \url{https://huggingface.co/google/medgemma-1.5-4b-it}},
  year         = {2026},
  note         = {Accessed 5 December 2026}
}

@misc{gemma4report,
  author        = {{Gemma Team}},
  title         = {{Gemma 4} Technical Report},
  year          = {2026},
  eprint        = {2607.02770},
  archivePrefix = {arXiv},
  primaryClass  = {cs.CL}
}

@misc{gemma3report,
  author        = {{Gemma Team}},
  title         = {{Gemma 3} Technical Report},
  year          = {2025},
  eprint        = {2503.19786},
  archivePrefix = {arXiv},
  primaryClass  = {cs.CL}
}

@article{singhal2023medpalm,
  author  = {Singhal, Karan and Azizi, Shekoofeh and Tu, Tao and others},
  title   = {Large language models encode clinical knowledge},
  journal = {Nature},
  volume  = {620},
  number  = {7972},
  pages   = {172--180},
  year    = {2023},
  doi     = {10.1038/s41586-023-06291-2}
}

@misc{saab2024medgemini,
  author        = {Saab, Khaled and Tu, Tao and Weng, Wei-Hung and others},
  title         = {Capabilities of {Gemini} Models in Medicine},
  year          = {2024},
  eprint        = {2404.18416},
  archivePrefix = {arXiv},
  primaryClass  = {cs.AI}
}

@misc{deepseek2025r1,
  author        = {{DeepSeek-AI}},
  title         = {{DeepSeek-R1}: Incentivizing Reasoning Capability in {LLMs} via Reinforcement Learning},
  year          = {2025},
  eprint        = {2501.12948},
  archivePrefix = {arXiv},
  primaryClass  = {cs.CL},
  note          = {Published in Nature 645:633--638 (2025)}
}

@article{jin2021medqa,
  author  = {Jin, Di and Pan, Eileen and Oufattole, Nassim and Weng, Wei-Hung and Fang, Hanyi and Szolovits, Peter},
  title   = {What Disease Does This Patient Have? {A} Large-Scale Open Domain Question Answering Dataset from Medical Exams},
  journal = {Applied Sciences},
  volume  = {11},
  number  = {14},
  pages   = {6421},
  year    = {2021},
  doi     = {10.3390/app11146421}
}

@inproceedings{pal2022medmcqa,
  author    = {Pal, Ankit and Umapathi, Logesh Kumar and Sankarasubbu, Malaikannan},
  title     = {{MedMCQA}: A Large-scale Multi-Subject Multi-Choice Dataset for Medical domain Question Answering},
  booktitle = {Proceedings of the Conference on Health, Inference, and Learning (CHIL)},
  series    = {Proceedings of Machine Learning Research},
  volume    = {174},
  year      = {2022},
  url       = {https://proceedings.mlr.press/v174/pal22a.html}
}

@inproceedings{jin2019pubmedqa,
  author    = {Jin, Qiao and Dhingra, Bhuwan and Liu, Zhengping and Cohen, William W. and Lu, Xinghua},
  title     = {{PubMedQA}: A Dataset for Biomedical Research Question Answering},
  booktitle = {Proceedings of the 2019 Conference on Empirical Methods in Natural Language Processing and the 9th International Joint Conference on Natural Language Processing (EMNLP-IJCNLP)},
  pages     = {2567--2577},
  year      = {2019},
  doi       = {10.18653/v1/D19-1259}
}

@inproceedings{hendrycks2021mmlu,
  author    = {Hendrycks, Dan and Burns, Collin and Basart, Steven and Zou, Andy and Mazeika, Mantas and Song, Dawn and Steinhardt, Jacob},
  title     = {Measuring Massive Multitask Language Understanding},
  booktitle = {International Conference on Learning Representations (ICLR)},
  year      = {2021},
  url       = {https://openreview.net/forum?id=d7KBjmI3GmQ}
}

@inproceedings{wang2024mmlupro,
  author    = {Wang, Yubo and Ma, Xueguang and Zhang, Ge and others},
  title     = {{MMLU-Pro}: A More Robust and Challenging Multi-Task Language Understanding Benchmark},
  booktitle = {Advances in Neural Information Processing Systems 37 (NeurIPS 2024), Datasets and Benchmarks Track},
  year      = {2024},
  doi       = {10.52202/079017-3018}
}

@inproceedings{zuo2025medxpertqa,
  author    = {Zuo, Yuxin and Qu, Shang and Li, Yifei and Chen, Zhangren and Zhu, Xuekai and Hua, Ermo and Zhang, Kaiyan and Ding, Ning and Zhou, Bowen},
  title     = {{MedXpertQA}: Benchmarking Expert-Level Medical Reasoning and Understanding},
  booktitle = {Proceedings of the 42nd International Conference on Machine Learning (ICML)},
  series    = {Proceedings of Machine Learning Research},
  volume    = {267},
  year      = {2025},
  url       = {https://proceedings.mlr.press/v267/zuo25a.html}
}

@inproceedings{deng2024tsguessing,
  author    = {Deng, Chunyuan and Zhao, Yilun and Tang, Xiangru and Gerstein, Mark and Cohan, Arman},
  title     = {Investigating Data Contamination in Modern Benchmarks for Large Language Models},
  booktitle = {Proceedings of the 2024 Conference of the North American Chapter of the Association for Computational Linguistics: Human Language Technologies (Volume 1: Long Papers)},
  pages     = {8706--8719},
  year      = {2024},
  doi       = {10.18653/v1/2024.naacl-long.482}
}

@inproceedings{shi2024mink,
  author    = {Shi, Weijia and Ajith, Anirudh and Xia, Mengzhou and Huang, Yangsibo and Liu, Daogao and Blevins, Terra and Chen, Danqi and Zettlemoyer, Luke},
  title     = {Detecting Pretraining Data from Large Language Models},
  booktitle = {International Conference on Learning Representations (ICLR)},
  year      = {2024},
  eprint    = {2310.16789},
  archivePrefix = {arXiv}
}

@inproceedings{oren2024proving,
  author    = {Oren, Yonatan and Meister, Nicole and Chatterji, Niladri and Ladhak, Faisal and Hashimoto, Tatsunori B.},
  title     = {Proving Test Set Contamination in Black Box Language Models},
  booktitle = {International Conference on Learning Representations (ICLR)},
  year      = {2024},
  eprint    = {2310.17623},
  archivePrefix = {arXiv}
}

@inproceedings{golchin2024timetravel,
  author    = {Golchin, Shahriar and Surdeanu, Mihai},
  title     = {Time Travel in {LLMs}: Tracing Data Contamination in Large Language Models},
  booktitle = {International Conference on Learning Representations (ICLR)},
  year      = {2024},
  eprint    = {2308.08493},
  archivePrefix = {arXiv}
}

@inproceedings{sainz2023trouble,
  author    = {Sainz, Oscar and Campos, Jon Ander and Garc{\'\i}a-Ferrero, Iker and Etxaniz, Julen and Lopez de Lacalle, Oier and Agirre, Eneko},
  title     = {{NLP} Evaluation in trouble: On the Need to Measure {LLM} Data Contamination for each Benchmark},
  booktitle = {Findings of the Association for Computational Linguistics: EMNLP 2023},
  year      = {2023},
  doi       = {10.18653/v1/2023.findings-emnlp.722}
}

@inproceedings{magar2022contamination,
  author    = {Magar, Inbal and Schwartz, Roy},
  title     = {Data Contamination: From Memorization to Exploitation},
  booktitle = {Proceedings of the 60th Annual Meeting of the Association for Computational Linguistics (Volume 2: Short Papers)},
  year      = {2022},
  doi       = {10.18653/v1/2022.acl-short.18}
}

@misc{xu2024survey,
  author        = {Xu, Cheng and Guan, Shuhao and Greene, Derek and Kechadi, M-Tahar},
  title         = {Benchmark Data Contamination of Large Language Models: A Survey},
  year          = {2024},
  eprint        = {2406.04244},
  archivePrefix = {arXiv},
  primaryClass  = {cs.CL}
}

@misc{zhou2023cheater,
  author        = {Zhou, Kun and Zhu, Yutao and Chen, Zhipeng and Chen, Wentong and Zhao, Wayne Xin and Chen, Xu and Lin, Yankai and Wen, Ji-Rong and Han, Jiawei},
  title         = {Don't Make Your {LLM} an Evaluation Benchmark Cheater},
  year          = {2023},
  eprint        = {2311.01964},
  archivePrefix = {arXiv},
  primaryClass  = {cs.CL}
}

@inproceedings{duan2024mia,
  author    = {Duan, Michael and Suri, Anshuman and Mireshghallah, Niloofar and Min, Sewon and Shi, Weijia and Zettlemoyer, Luke and Tsvetkov, Yulia and Choi, Yejin and Evans, David and Hajishirzi, Hannaneh},
  title     = {Do Membership Inference Attacks Work on Large Language Models?},
  booktitle = {Conference on Language Modeling (COLM)},
  year      = {2024},
  eprint    = {2402.07841},
  archivePrefix = {arXiv}
}

@article{bedi2025nota,
  author  = {Bedi, Suhana and Jiang, Yixing and Chung, Philip and Koyejo, Sanmi and Shah, Nigam},
  title   = {Fidelity of Medical Reasoning in Large Language Models},
  journal = {JAMA Network Open},
  volume  = {8},
  number  = {8},
  pages   = {e2526021},
  year    = {2025},
  doi     = {10.1001/jamanetworkopen.2025.26021}
}

@inproceedings{zheng2024selectors,
  author    = {Zheng, Chujie and Zhou, Hao and Meng, Fandong and Zhou, Jie and Huang, Minlie},
  title     = {Large Language Models Are Not Robust Multiple Choice Selectors},
  booktitle = {International Conference on Learning Representations (ICLR)},
  year      = {2024},
  eprint    = {2309.03882},
  archivePrefix = {arXiv}
}

@inproceedings{pezeshkpour2024order,
  author    = {Pezeshkpour, Pouya and Hruschka, Estevam},
  title     = {Large Language Models Sensitivity to The Order of Options in Multiple-Choice Questions},
  booktitle = {Findings of the Association for Computational Linguistics: NAACL 2024},
  year      = {2024},
  doi       = {10.18653/v1/2024.findings-naacl.130}
}

@inproceedings{alzahrani2024benchmarks,
  author    = {Alzahrani, Norah and Alyahya, Hisham Abdullah and Alnumay, Yazeed and others},
  title     = {When Benchmarks are Targets: Revealing the Sensitivity of Large Language Model Leaderboards},
  booktitle = {Proceedings of the 62nd Annual Meeting of the Association for Computational Linguistics (Volume 1: Long Papers)},
  year      = {2024},
  doi       = {10.18653/v1/2024.acl-long.744}
}

@inproceedings{sclar2024spurious,
  author    = {Sclar, Melanie and Choi, Yejin and Tsvetkov, Yulia and Suhr, Alane},
  title     = {Quantifying Language Models' Sensitivity to Spurious Features in Prompt Design or: How {I} learned to start worrying about prompt formatting},
  booktitle = {International Conference on Learning Representations (ICLR)},
  year      = {2024},
  eprint    = {2310.11324},
  archivePrefix = {arXiv}
}

@inproceedings{kwon2023vllm,
  author    = {Kwon, Woosuk and Li, Zhuohan and Zhuang, Siyuan and Sheng, Ying and Zheng, Lianmin and Yu, Cody Hao and Gonzalez, Joseph E. and Zhang, Hao and Stoica, Ion},
  title     = {Efficient Memory Management for Large Language Model Serving with {PagedAttention}},
  booktitle = {Proceedings of the 29th Symposium on Operating Systems Principles (SOSP)},
  year      = {2023},
  doi       = {10.1145/3600006.3613165}
}

@inproceedings{hu2022lora,
  author    = {Hu, Edward J. and Shen, Yelong and Wallis, Phillip and Allen-Zhu, Zeyuan and Li, Yuanzhi and Wang, Shean and Wang, Lu and Chen, Weizhu},
  title     = {{LoRA}: Low-Rank Adaptation of Large Language Models},
  booktitle = {International Conference on Learning Representations (ICLR)},
  year      = {2022},
  url       = {https://openreview.net/forum?id=nZeVKeeFYf9}
}

@book{efron1993bootstrap,
  author    = {Efron, Bradley and Tibshirani, Robert J.},
  title     = {An Introduction to the Bootstrap},
  publisher = {Chapman \& Hall},
  address   = {New York},
  year      = {1993},
  doi       = {10.1007/978-1-4899-4541-9}
}

@article{mcnemar1947,
  author  = {McNemar, Quinn},
  title   = {Note on the Sampling Error of the Difference Between Correlated Proportions or Percentages},
  journal = {Psychometrika},
  volume  = {12},
  number  = {2},
  pages   = {153--157},
  year    = {1947},
  doi     = {10.1007/BF02295996}
}

@article{toksoz2026medilora,
  author  = {Bayat Toks{\"o}z, Seda and I{\c{s}}{\i}k, G{\"u}ltekin and Pa{\c{c}}al, {\.I}shak and Kele{\c{s}}, Ay{\c{s}}e},
  title   = {{MediLoRA}: Clinical-risk-guided low-rank adaptation for parameter-efficient medical question answering},
  journal = {Intelligence-Based Medicine},
  volume  = {15},
  pages   = {100469},
  year    = {2026},
  doi     = {10.1016/j.ibmed.2026.100469}
}

@article{toksoz2026qlora,
  author  = {Bayat Toks{\"o}z, Seda and I{\c{s}}{\i}k, G{\"u}ltekin},
  title   = {A Comparative Evaluation of {QLoRA} and {AdaLoRA} for Parameter-Efficient Fine-Tuning of Large Language Models on Medical Textbook Question Answering},
  journal = {Artificial Intelligence in Applied Sciences},
  volume  = {2},
  number  = {1},
  pages   = {27--31},
  year    = {2026},
  doi     = {10.69882/adba.ai.2026014}
}

@article{toksoz2027ehraudit,
  author  = {Bayat Toks{\"o}z, Seda and I{\c{s}}{\i}k, G{\"u}ltekin and G{\"u}lbetekin, Eda and Ta{\c{s}}polat, Esra Rabia},
  title   = {Auditing diagnosis-conditioned electronic health record exports for secondary use: A selection-aware study in child and adolescent psychiatry},
  journal = {International Journal of Medical Informatics},
  volume  = {223},
  pages   = {106742},
  year    = {2027},
  doi     = {10.1016/j.ijmedinf.2026.106742}
}

@article{toksoz2026sqlora,
  author  = {Bayat Toks{\"o}z, Seda and I{\c{s}}{\i}k, G{\"u}ltekin},
  title   = {{SQ-LoRA}: Memory-Efficient Language Model Compression Through Stable-Rank-Guided Quantization for Edge Computing Applications},
  journal = {Applied Sciences},
  volume  = {16},
  number  = {4},
  pages   = {2113},
  year    = {2026},
  doi     = {10.3390/app16042113}
}

@misc{toksoz2026data,
  author    = {Bayat Toks{\"o}z, Seda and I{\c{s}}{\i}k, G{\"u}ltekin},
  title     = {Per-item results of an independent, contamination-aware audit of {MedGemma 2} against its base model {Gemma 4}},
  year      = {2026},
  publisher = {Zenodo},
  version   = {1.0},
  doi       = {10.5281/zenodo.24876261},
  note      = {Dataset}
}

\clearpage

\appendix
\section{Prompts}
\label{app:prompts}

\noindent Multiple-choice prompt (\texttt{mcq-v1}):
\begin{quote}\small\ttfamily\raggedright
Answer the following multiple-choice medical question. End your response with a final line of the form "Answer: X",
where X is the letter of the single best option.\\[0.5em]
Question: \{question\}\\[0.5em]
\{A. option\}\\ \{B. option\}\\ \ldots
\end{quote}

\noindent With context (PubMedQA, \texttt{mcq-baglam-v1}): the first sentence reads ``\ldots medical question using the
given context.'' and the line ``Context: \{abstract\}'' precedes the question.

\noindent Option-completion probe: the question stem, then the options before the masked option, one per line, then
the masked option's letter and a full stop (for example ``C.''); no chat template, no instruction.

\section{Answer extraction (v3)}
\label{app:extractor}

Rules are applied in order to the final response, with the model's reasoning removed; the first rule that finds a
valid option letter wins, and within a rule the last match is taken.
\begin{enumerate}
\item A line of the form ``Answer: X'' (case-insensitive, optional ``Final'', markdown emphasis and brackets allowed).
\item A \texttt{\textbackslash boxed\{X\}} expression (added in v2).
\item A looser in-line pattern such as ``the answer is X''.
\item A response consisting of a single letter.
\item The last non-empty line consists of an option letter and text matching that option, or of text equal to exactly
one option (added in v3).
\end{enumerate}

\section{Dataset revisions}
\label{app:data}

\begin{table}[h]
\centering\small
\begin{adjustbox}{max width=\textwidth}
\begin{tabular}{@{}lll@{}}
\toprule
Dataset & Hugging Face repository & Revision \\
\midrule
MedQA (test and train) & \texttt{GBaker/MedQA-USMLE-4-options} & \texttt{0fb93dd23a73} \\
MedMCQA & \texttt{openlifescienceai/medmcqa} & \texttt{91c6572c4540} \\
PubMedQA & \texttt{qiaojin/PubMedQA} (\texttt{pqa\_labeled}) & \texttt{9001f2853fb8} \\
MMLU & \texttt{cais/mmlu} & \texttt{c30699e8356d} \\
MMLU-Pro & \texttt{TIGER-Lab/MMLU-Pro} & \texttt{b189ec765aa7} \\
MedXpertQA & \texttt{TsinghuaC3I/MedXpertQA} (\texttt{Text/test}) & \texttt{7e7c465a68eb} \\
\bottomrule
\end{tabular}
\end{adjustbox}
\end{table}

{\sloppy\noindent PubMedQA test identifiers were taken from the official repository's file
\texttt{test\_ground\_truth.json} (commit \texttt{1cbae8e92f72}). For MedXpertQA the answer-choice list embedded at
the end of the question text was removed, because the options are given separately.\par}

\section{Supplementary tables}

\begin{table}[h]
\centering\small
\caption{MedQA accuracy (\%) by sampling seed (card protocol, 1,273 items).}
\label{tab:seeds}
\begin{tabular}{@{}ll ccc c r@{}}
\toprule
Model & Thinking & Seed 1 & Seed 2 & Seed 3 & Mean & Median tokens \\
\midrule
MedGemma 2 E4B & on & 84.0 & 83.7 & 83.0 & 83.5 & 3,445--3,553 \\
MedGemma 2 E4B & off & 80.2 & 81.4 & 80.8 & 80.8 & 603--608 \\
Gemma 4 E4B & on & 75.6 & 75.6 & 76.4 & 75.9 & 1,167--1,186 \\
Gemma 4 E4B & off & 75.4 & 75.6 & 76.5 & 75.9 & 581--588 \\
MedGemma 1.5 4B & off & 64.7 & 65.9 & 66.2 & 65.6 & 798--816 \\
\bottomrule
\end{tabular}

\end{table}

\begin{table}[h]
\centering\small
\caption{Positive control: mean training loss on the seen and unseen halves after each epoch.}
\label{tab:loss}
\begin{adjustbox}{max width=\textwidth}
\begin{tabular}{@{}lcccc@{}}
\toprule
Contamination form & Epoch 0 & Epoch 1 & Epoch 2 & Epoch 3 \\
\midrule
Text exposure (seen / unseen) & 3.01 / 3.00 & 1.32 / 1.49 & 1.01 / 1.51 & 0.68 / 1.73 \\
Answer memorization (seen / unseen) & 5.42 / 5.40 & 0.11 / 0.24 & 0.05 / 0.35 & 0.008 / 0.71 \\
\bottomrule
\end{tabular}
\end{adjustbox}
\end{table}

\end{document}